\documentclass{article}

\PassOptionsToPackage{dvipsnames,table}{xcolor}
\usepackage{aditi}
\usepackage{style}

\usepackage{microtype}
\usepackage{xspace}
\usepackage{booktabs}
\usepackage{multirow}
\usepackage{multicol}
\usepackage{lineno}
\usepackage{array}
\usepackage{algorithm}
\usepackage{algorithmic}
\usepackage{tabularx}
\usepackage{cleveref}

\newcolumntype{Y}{>{\centering\arraybackslash}X}
\definecolor{darkblue}{rgb}{0.0,0.0,0.55}
\hypersetup{colorlinks=true,citecolor=darkblue,linkcolor=darkblue,urlcolor=darkblue,
  pdfauthor={Xingjian Tao, Yifan Song, Yiwei Wang, Yujun Cai, Xinghua Qu, and Jing Tang}}
\titlespacing*{\paragraph}{0pt}{1.5ex plus .2ex minus .2ex}{1em}

\title{VeriWeb-RL: Agentic Reinforcement Learning for Multimodal Web Generation with Verifiable Rewards}

\setauthors{Xingjian~Tao\textsuperscript{1}, Yifan~Song\textsuperscript{2},
Yiwei~Wang\textsuperscript{3}, Yujun~Cai\textsuperscript{3},
Xinghua~Qu\textsuperscript{4}, and Jing~Tang\textsuperscript{1,5,*}}
\setaffils{\textsuperscript{1}The Hong Kong University of Science and Technology (Guangzhou)\\
\textsuperscript{2}Nanyang Technological University, Singapore\affilsep
\textsuperscript{3}Southeast University\\
\textsuperscript{4}Independent Researcher\affilsep
\textsuperscript{5}The Hong Kong University of Science and Technology\\
\textsuperscript{*}Corresponding author: Jing Tang}
\setemail{taoxj2001@outlook.com}
\setTitleruleGap{0.75pt}

\let\ForumCode\empty
\let\ForumWebsite\empty
\let\ForumEmails\empty

\newcommand{\method}{\textsc{VeriWeb-RL}\xspace}

\begin{document}
% Keep natural paragraph spacing instead of stretching gaps around large floats.
\raggedbottom

\maketitle

\begin{abstract}
Multimodal web generation is inherently an agentic task that requires models to coordinate structure, visual design, and diverse media elements. While reinforcement learning offers a promising way to improve such agents beyond supervised imitation, its effectiveness depends on the quality of the reward signals. Existing approaches often rely on costly VLM-based judgments, which can be noisy, difficult to reproduce, and inefficient for large-scale online optimization. Simple handcrafted rules, in turn, provide only limited feedback on visual quality. We propose \method, an agentic reinforcement learning framework for multimodal web generation with verifiable rewards. \method combines browser-grounded geometry with screenshot-level visual structure to compute deterministic rewards for a fixed rendered page and scoring configuration, without a VLM reward judge. A shared final-page reward jointly optimizes planning and HTML generation through GRPO. Experiments on MM-WebGen-Bench show improvements over the Qwen3.5-9B base model across all six evaluated dimensions, with reward ablations supporting the complementary roles of geometry and screenshot feedback. Supplementary evaluation on WebGen-Bench shows no observed degradation in the base model's general webpage-generation capabilities.

\end{abstract}

\section{Introduction}
Large language models (LLMs) and multimodal large language models (MLLMs)~\citep{liu2023visual, liu2024improved, li2024llava, alayrac2022flamingo, team2023gemini, bai2023qwen, wang2024qwen2, bai2025qwen2} have rapidly advanced automated front-end development, enabling models to translate natural-language instructions or visual references into executable webpages~\citep{si2025design2code}.
These models can also serve as agents that choose actions in response to what they observe. For example, a research agent can issue follow-up searches as it gathers evidence~\citep{cheng2025agent, jin2025search, team2025tongyi, baek2025researchagent}, while a GUI agent can use a screenshot to decide which control to click~\citep{lin2024showui, tao2025understanding, tao2026mitigating, nguyen2024gui, wu2025dimo, gou2025uground, li2025screenspot}.
More recently, webpage generation has evolved beyond one-shot code synthesis toward an agentic paradigm, in which a model must plan the overall page structure, coordinate heterogeneous generation tools, assemble images, videos, and visualizations, and iteratively refine the rendered result~\citep{li2026mm}. This process requires not only syntactically valid code but also coherent visual composition and effective coordination between textual, structural, and multimodal elements. Consequently, high-quality web generation is better viewed as a sequential decision-making problem than as conventional code completion.

Reinforcement learning (RL) provides a natural mechanism for improving such agents beyond supervised imitation. Recent progress in reasoning models has demonstrated that reinforcement learning from verifiable outcomes can optimize complex generation behaviors without requiring dense human annotations~\citep{guo2025deepseek}. This paradigm has also begun to extend to website generation. For example, WebGen-R1 trains language models to generate functional and visually appealing websites through reinforcement learning, combining structural and execution-grounded signals with vision-based aesthetic supervision~\citep{jiang2026webgen}. These developments suggest that agentic reinforcement learning is a promising route toward stronger and more autonomous web-generation systems.

\begin{wrapfigure}{R}{0.54\textwidth}
    \centering
    \includegraphics[width=\linewidth]{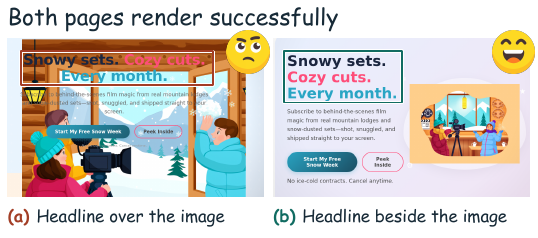}
    \caption{Subscription page layouts from (a)~\mbox{Qwen3.5-9B} and (b)~\method. The headline overlaps the illustration only in (a).}
    \label{fig:intro_layout_motivation}
\end{wrapfigure}
Applying RL to multimodal web generation raises a question: what should the agent receive credit for when several layouts could satisfy the same brief?
Consider the two subscription pages in Figure~\ref{fig:intro_layout_motivation}. Both render successfully and display the same headline. In (a), part of the lettering is hard to distinguish against the detailed illustration. In (b), the headline is easier to read on a plain background beside the image.
A reward based only on successful rendering would score the two pages equally. Scoring them against a single reference layout would pose a different problem: a designer could place the headline above the image and keep it just as legible.
Feedback from the rendered page can thus inform both the plan and its HTML/CSS implementation without prescribing a particular arrangement.
Some aspects of the result are directly measurable, such as how far text extends beyond its container. Others, such as whether an illustration suits the tone of the page, call for judgment.
Existing benchmarks use multimodal or LLM-based judges to assess these broader qualities~\citep{wang2026webgen, liu2026webcoderbench, li2026mm}. During online RL, however, running a large vision-language model (VLM) on every sampled page adds inference cost, and an overall score alone does not tell us which layout defect, if any, accounts for it.

This motivates a complementary direction: turning properties of the rendered interface itself into verifiable training signals. Rather than relying solely on a model's holistic judgment of whether a webpage looks good, we can explicitly check many important layout failures using observable browser states. Related work in slide generation has shown that verifiable visual rewards can capture concrete aesthetic defects and serve as efficient supervision for reinforcement learning~\citep{pan2026aeslides}. Yet multimodal webpages present a more challenging setting: they are rendered through complex HTML/CSS structures, may extend over long scrolling surfaces, and combine text, interactive components, images, videos, and charts whose visual relationships are not fully described by source code alone. Designing effective verifiable rewards for agentic web generation therefore requires connecting structured browser information with the visual organization of the rendered page.

We introduce \method, an agentic reinforcement learning framework that trains a multimodal webpage generator from design briefs without reference plans or webpages.
Given a brief, the Planner specifies the layout and required media. The Writer uses both the brief and the plan to produce HTML/CSS, with placeholders for images, videos, and charts during training.
We render the page in a browser and use element geometry to detect unintended overlaps, overflow, and insufficient clearance from page edges. We also measure how far the elements' weighted centroid lies from the center of the page.
Even when the centroid is near the center, however, a broad area of similar color can occupy much of one side. To capture this distinction, we group neighboring screenshot patches of similar color and compare how much of the largest connected region falls in the left and right halves of the page.
Both the geometry and screenshot rewards can be recomputed from the same rendering under fixed scoring rules, without invoking a VLM judge.

We train the Planner and Writer as two stages of a shared policy using Group Relative Policy Optimization (GRPO).
For each brief, we sample several plans and their corresponding implementations. We score each final page once by combining the two rewards, then compare its score with those of the other pages generated for the same brief.
The resulting advantage applies to the generated tokens of both the plan and its HTML/CSS implementation. We weight the stages equally so that the longer Writer response does not dominate the update. The Planner thus learns from the page its plan leads to, without a separate score for the plan itself.
To test whether this feedback improves completed webpages, we replace the placeholders with generated assets and evaluate on MM-WebGen-Bench. \method improves on Qwen3.5-9B~\citep{qwen3.5} across all six benchmark metrics, and removing either reward lowers the average score.
A supplementary evaluation on WebGen-Bench shows no decline in functionality, aesthetic alignment, or rendering reliability relative to the base model.

Our contributions are summarized as follows:

\begin{enumerate}
    \item We formulate multimodal webpage generation as an agentic reinforcement learning problem and identify reliable, scalable reward design as a key bottleneck for improving web generation agents.

    \item We propose \method, which derives verifiable rewards from browser-rendered webpages by combining structured browser evidence with screenshot-level visual structure, enabling joint Planner--Writer optimization without a VLM reward judge during RL training.

    \item We demonstrate improvements in multimodal webpage quality on MM-WebGen-Bench, analyze the contributions of both reward components through ablations, and use WebGen-Bench to verify that the evaluated base-model capabilities are preserved.
\end{enumerate}

\section{Related Work}\label{sec:related_work}

\subsection{Webpage Code Generation}

Recent LLMs have enabled webpage generation from natural-language instructions and visual references~\citep{lu2026webgen, lu2026fullstackagentenhancingagenticfullstack, lu2025webgenagentenhancinginteractivewebsite, xiao2026comuicodercomponentbasedreusableui, chen2026webgrader, dou2026webcoder, leviathan2026generative, jiang2026screencoder}.
Web2Code~\citep{yun2024web2code} introduces a large-scale dataset and evaluation framework for training and evaluating multimodal LLMs on webpage understanding and screenshot-to-HTML code generation. UniCoder~\citep{zheng2026unicoder} improves visual-to-code generation through symbolic attribute alignment rewards and reference-guided optimization, providing fine-grained structural supervision beyond coarse visual similarity metrics. Design2Code~\citep{si2025design2code} shows that even strong models struggle with visual-element recall and accurate layout reconstruction, while WebGen-V Bench~\citep{wang2026webgen} and WebCoderBench~\citep{liu2026webcoderbench} introduce structured representations and interpretable metrics for instruction-to-HTML and web-application generation. More recent systems, such as MM-WebAgent~\citep{li2026mm}, extend generation to agentic settings by jointly planning layouts, visual assets, and interactive content through iterative reflection. These works primarily study generation pipelines and evaluation, whereas we investigate how rendered webpage structure can provide training feedback for web-generation agents.

\subsection{Agentic Reinforcement Learning}
DeepSeekMath~\citep{shao2024deepseekmath} introduces GRPO, while DeepSeek-R1~\citep{guo2025deepseek} further demonstrates the potential of large-scale reinforcement learning for eliciting complex reasoning. Building on these advances, reinforcement learning has become an effective paradigm for improving both reasoning and agentic behavior~\citep{zhang2025landscape, wang2025ragen, cheng2025agent, wang2026steppo, wang2026ragen, zhang2026rapo, xi2025agentgym, qian2025userrl, team2026kimi, feng2026retool}. WebAgent-R1~\citep{wei2025webagent} introduces an end-to-end multi-turn reinforcement learning framework that trains LLMs to perform complex web tasks through direct interactions with web environments using only binary task-success rewards.
WebGen-R1~\citep{jiang2026webgen} combines structural constraints, execution-based functional feedback, and vision-based aesthetic supervision for project-level website generation. However, model-based visual evaluation can be costly and difficult to verify during online optimization. Visual quality involves continuous properties such as alignment, spacing, composition, and balance, which conventional outcome-based rewards do not fully capture. Although multimodal models can assess these properties, repeated inference is expensive and their judgments may provide limited insight into specific defects.

\section{Methodology}

\subsection{\method Overview}

\paragraph{Limitations of VLM Judges.}
VLM judges can assess overall webpage quality, but using them in online agentic RL has two limitations. First, their scores rely on model-based judgments rather than explicit checks of observable defects, making the feedback difficult to verify independently or trace to specific layout errors. Second, scoring every sampled trajectory requires repeated VLM inference on rendered screenshots, adding computational cost and latency to the training loop. These limitations motivate \method, which computes rewards from browser geometry and screenshot-level visual structure using explicit geometric calculations and pixel operations. Given the same rendered page and scoring configuration, each score can be recomputed and traced to measurable properties without invoking an external VLM judge. This provides low-cost, verifiable feedback for policy optimization, while broader semantic and aesthetic quality is assessed separately through benchmark evaluation.

\paragraph{Method Overview.}
Given a multimodal webpage-generation instruction $x$, our goal is to optimize a web-generation agent $\pi_\theta$ to produce an executable, content-complete, and visually well-structured webpage. The agent generates a sequence of actions $\tau=(a_1,\ldots,a_T)$, resulting in an executable webpage $H_\tau$ with its HTML/CSS structure and associated multimodal assets. Because many visual defects become apparent only after rendering, source-code evaluation alone cannot provide sufficient feedback on visual quality.

In our implementation, a trajectory consists of a Planner stage that generates a JSON plan describing the page layout and required assets, followed by a Writer stage that generates HTML/CSS conditioned on the instruction and the plan. Both stages use the same policy. During RL, image, video, and chart regions are represented by placeholders, so the training loop optimizes their placement and surrounding structure without invoking asset-generation models. These placeholders are replaced with generated assets for multimodal evaluation.

\begin{figure}[t]
    \centering
    \includegraphics[width=\linewidth]{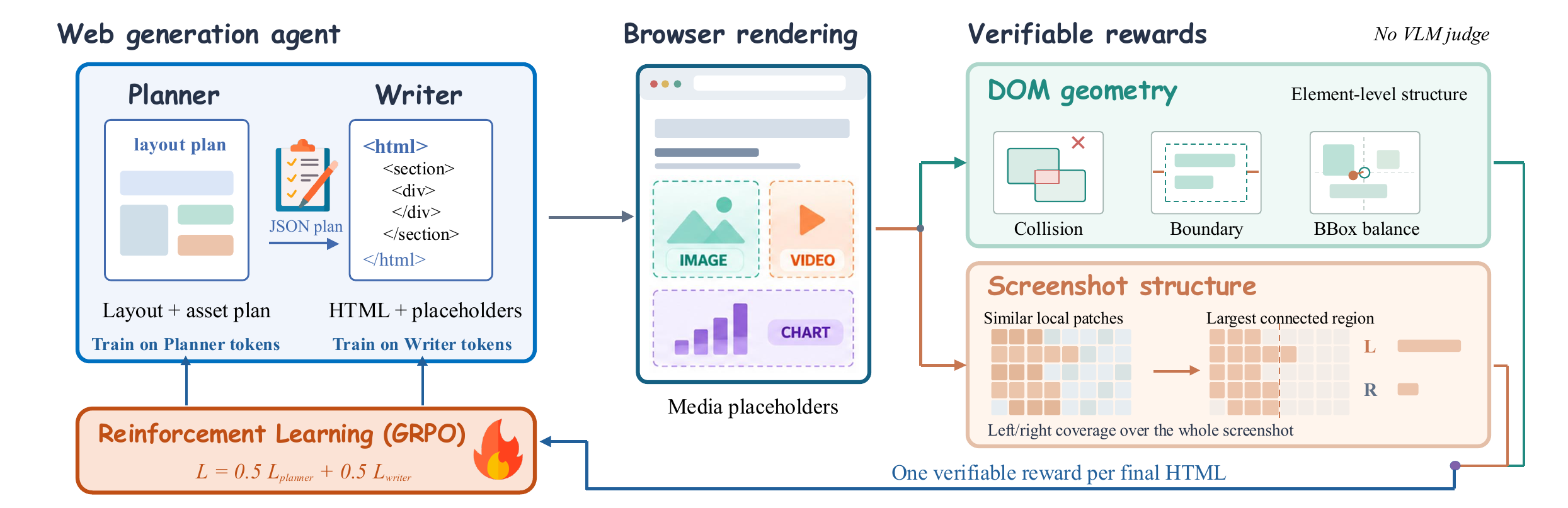}
    \caption{Overview of \method. Verifiable rewards from rendered webpages jointly optimize the Planner and Writer through GRPO.}
    \label{fig:method_overview}
\end{figure}

To evaluate the visual outcome of each trajectory, \method derives verifiable feedback directly from the rendered webpage, as shown in Figure~\ref{fig:method_overview}. Each generated webpage is rendered in a browser environment, from which we obtain browser-grounded structural information $\mathcal{B}_\tau$ and the corresponding full-page screenshot $I_\tau$:

\begin{equation}
\mathcal{E}(H_\tau)
\rightarrow
\left(\mathcal{B}_\tau, I_\tau\right).
\end{equation}

These two observations provide complementary feedback at different levels. The browser state captures element-level geometric properties, while the rendered screenshot reflects the global visual organization of the page. Accordingly, we define the overall verifiable reward as

\begin{equation}
R_{\mathrm{veri}}(\tau) =
\lambda_{\mathrm{b}}R_{\mathrm{browser}}(\mathcal{B}_\tau)
+
\lambda_{\mathrm{v}}R_{\mathrm{visual}}(I_\tau),
\end{equation}

where $R_{\mathrm{browser}}$ evaluates browser-grounded layout structure and $R_{\mathrm{visual}}$ captures complementary screenshot-level visual structure. Both signals are computed from observable properties of the rendered webpage without requiring an external VLM judge during training.

We integrate $R_{\mathrm{veri}}$ into Group Relative Policy Optimization (GRPO). For each instruction, we sample multiple generation trajectories from the current policy and render the resulting webpages in the browser environment. Their verifiable rewards are then used to compute group-relative advantages and update the web-generation agent. In this way, \method optimizes generation behavior according to the visual outcomes of the generated webpages.

\subsection{Browser-Grounded Verifiable Layout Rewards}
\label{sec:dom_reward}

Inspired by AeSlides~\citep{pan2026aeslides}, we capture element-level layout quality by extracting visually meaningful DOM elements from the rendered webpage together with their bounding boxes, semantic categories, and hierarchical relations. The extracted elements are flattened and deduplicated, and their coordinates are normalized by the width and full height of the rendered page. This representation captures the browser's actual spatial arrangement, including content below the initial viewport, rather than relying on HTML nesting alone. We derive three complementary rewards from this representation.

\paragraph{Collision Reward.}
We distinguish three types of geometric failure: unintended pairwise overlap, child elements escaping their parent containers, and content overflowing the page. Pairwise overlap is assessed using DOM relationships, element categories, and text glyph boxes, so legitimate containment or background layering need not be treated as a collision. The overlap penalty is normalized by the total area of the scored elements, while the escape term accounts for all eligible children, not only those that violate containment. The three penalties are combined and mapped to a bounded reward through a decreasing smooth function, giving lower scores to more severe collisions.

\paragraph{Boundary Reward.}
This term measures whether foreground content, such as text, controls, and cards, maintains sufficient clearance from page edges. We compare horizontal and vertical clearances with safety margins defined relative to the page dimensions, average the resulting shortfalls, and weight them by element category. Intentional full-bleed regions are excluded by the boundary rules. Unlike the overflow term, which detects content extending beyond the page, this reward also discourages content that remains inside the page but is placed too close to an edge.

\paragraph{Balance Reward.}
We summarize the spatial distribution of DOM elements using an area- and category-weighted centroid. For element $j$ with normalized center $\mathbf{c}_j$, area $a_j$, and category weight $\omega_j$, the centroid is
\begin{equation}
\mathbf{C} = \frac{\sum_j a_j\omega_j\mathbf{c}_j}{\sum_j a_j\omega_j}.
\end{equation}
An elliptical distance from the page center measures horizontal and vertical imbalance with different tolerances. Small offsets are tolerated, while larger displacements reduce the reward smoothly. We combine scores from the original element-weighting scheme and a media-aware variant that treats image, video, and chart placeholders as visual assets and ignores their explanatory text. This allows planned media regions to contribute to geometric balance before their contents are generated.

When all three components are available, the browser-grounded reward is

\begin{equation}
R_{\mathrm{browser}} =
\lambda_{\mathrm{col}}R_{\mathrm{col}}
+
\lambda_{\mathrm{bd}}R_{\mathrm{bd}}
+
\lambda_{\mathrm{bal}}R_{\mathrm{bal}},
\end{equation}

where $R_{\mathrm{col}}$, $R_{\mathrm{bd}}$, and $R_{\mathrm{bal}}$ denote the collision, boundary, and balance rewards, respectively, with weights $0.50$, $0.25$, and $0.25$. If a component is unavailable, the remaining weights are renormalized rather than treating the missing score as zero. Appendix~\ref{app:dom_reward} gives the penalty mappings, thresholds, and media-weighting details. These signals characterize geometric defects at the element level; they do not fully describe the continuous visual regions in a screenshot, motivating the complementary page-level reward introduced next.

\subsection{Screenshot-Level Visual Structure Reward}

The browser-grounded rewards above detect overlap and boundary violations and assess balance through an area- and category-weighted centroid. However, this geometric summary does not capture the connectivity of similarly colored regions in the rendered page. A page can satisfy the geometric checks and have a centered centroid while its largest connected visual region is concentrated on one side. Bounding boxes and element categories alone do not describe this appearance-level asymmetry. We therefore introduce a screenshot-level reward that measures the spatial imbalance of the dominant connected visual region, complementing the DOM-based checks with directly verifiable feedback from rendered pixels.

Our design is inspired by the UI connected graph introduced in ShowUI \citep{lin2024showui}, which groups visually similar neighboring regions in a screenshot to identify redundant visual tokens. We adapt and extend this idea for webpage layout optimization. Instead of using the graph for token selection, we treat its connected components as a structural representation of the rendered webpage and derive a verifiable reward from their spatial distribution.

Given the rendered screenshot $I_\tau$, we construct a UI graph by partitioning the image into local visual nodes and connecting neighboring nodes with similar visual features. These features are normalized RGB patch vectors, so graph construction uses pixel operations rather than a learned visual encoder. We then identify the largest connected component, which represents the dominant continuous visual region of the page. Let $N$ be the total number of graph nodes, and let $N_{\mathrm{L}}$ and $N_{\mathrm{R}}$ count the nodes of this component in the left and right halves of the screenshot. Its whole-image coverage fractions are $f_{\mathrm{L}}=N_{\mathrm{L}}/N$ and $f_{\mathrm{R}}=N_{\mathrm{R}}/N$. We measure its structural asymmetry as

\begin{equation}
P_{\mathrm{visual}} =
\left|
f_{\mathrm{L}}-f_{\mathrm{R}}
\right|.
\end{equation}

Unlike the original UI graph formulation, which identifies redundant visual regions for efficient token processing, our formulation explicitly models the \emph{spatial distribution} of the dominant visual structure. Moreover, coverage is normalized with respect to the entire screenshot rather than the connected component itself, jointly accounting for the dominant region's size and asymmetry. We define $R_{\mathrm{visual}}=-P_{\mathrm{visual}}$ and use $\lambda_{\mathrm{b}}=1$ and $\lambda_{\mathrm{v}}=0.5$, yielding $R_{\mathrm{veri}}=R_{\mathrm{browser}}-0.5P_{\mathrm{visual}}$ for successfully evaluated pages. Invalid plans, empty HTML, or rendering and scoring failures receive a reward of $-1$.

Together, the browser-grounded and screenshot-level rewards provide complementary geometric and appearance-based feedback, allowing \method to capture structural asymmetries that DOM geometry alone does not fully characterize.

\subsection{Agentic Reinforcement Learning with Verifiable Rewards}

We use the proposed verifiable rewards as the optimization signal for agentic reinforcement learning. Given an instruction $x$, we sample a group of complete generation trajectories $\{\tau_i\}_{i=1}^{G}$ from the current policy, where $\tau_i=(p_i,h_i)$ pairs a Planner response with its Writer response. The final HTML is rendered and scored once per trajectory to obtain $R_{\mathrm{veri}}(\tau_i)$. The rewards are normalized within each group to obtain the relative advantage

\begin{equation}
A_i =
\frac{
R_{\mathrm{veri}}(\tau_i)-\mu_R
}{
\sigma_R+\epsilon
},
\end{equation}

where $\mu_R$ and $\sigma_R$ denote the mean and sample standard deviation of the $G$ trajectory rewards, and $\epsilon>0$ ensures numerical stability. The same reward and advantage are assigned to both stages of a trajectory; representing the two stages as separate training rows does not create additional samples for computing group statistics.

For stage $s\in\{\mathrm{P},\mathrm{W}\}$, let $r_{i,t}^{s}$ be the ratio of the current policy's probability to the old policy's probability for generated token $t$, conditioned on the stage input and preceding tokens. The Writer input includes the sampled plan, but only generated response tokens contribute to the policy loss. The clipped token loss is

\begin{equation}
\ell_{i,t}^{s} = -
\min
\left(
r_{i,t}^{s}A_i,
\mathrm{clip}(r_{i,t}^{s},1-\epsilon_{\mathrm{low}},1+\epsilon_{\mathrm{high}})A_i
\right).
\end{equation}

We use $\epsilon_{\mathrm{low}}=0.2$ and $\epsilon_{\mathrm{high}}=0.3$. For negative advantages, dual clipping replaces this token loss by $\min(\ell_{i,t}^{s},-3A_i)$. We average the resulting losses within each response before averaging across trajectories. With $T_i^s$ denoting the number of generated tokens, the stage losses and overall objective are

\begin{equation}
\begin{aligned}
\mathcal{L}_{s} &= \frac{1}{G}\sum_{i=1}^{G}\frac{1}{T_i^s}\sum_{t=1}^{T_i^s}\ell_{i,t}^{s},\\
\mathcal{L}_{\mathrm{GRPO}} &= 0.5\mathcal{L}_{\mathrm{P}}+0.5\mathcal{L}_{\mathrm{W}}+\beta\mathcal{L}_{\mathrm{KL}}.
\end{aligned}
\end{equation}

Here $\mathcal{L}_{\mathrm{KL}}$ is the response-normalized KL penalty against the frozen base policy. Equal stage weights prevent the longer Writer response from dominating solely through its token count. KL regularization is added to the loss rather than subtracted from the shared trajectory reward. Thus, both planning and HTML generation are updated using the quality of the same final page.

Unlike approaches that rely on VLM-based aesthetic judgments during training, \method obtains its optimization signal directly from observable properties of the rendered environment. With fixed rendering and scoring settings, this provides reproducible layout feedback without repeated inference by an external reward judge.

\section{Experiments}
\label{sec:experiments}

Our experiments primarily assess multimodal webpage generation on MM-WebGen-Bench~\citep{li2026mm}. We additionally use WebGen-Bench~\citep{lu2026webgen} to examine whether the base model's general webpage-generation capabilities are preserved after optimizing multimodal quality.

\subsection{Experimental Setup}
\label{sec:exp_setup}

\paragraph{Benchmarks.}
We use a primary benchmark for multimodal quality and a supplementary benchmark for capability preservation.
\textbf{MM-WebGen-Bench}~\citep{li2026mm}\footnote{\url{https://huggingface.co/datasets/microsoft/MM-WebGen-Bench}} is our primary benchmark for multimodal webpage generation. Its released test split contains 120 curated design prompts spanning 11 scene categories and 11 visual styles, with multimodal compositions covering 8 image types, 4 video types, and 17 chart types. The benchmark evaluates both complete webpages and individual assets, making it suitable for examining whether improved layout quality is accompanied by coherent images, videos, and charts.
\textbf{WebGen-Bench}~\citep{lu2026webgen}\footnote{\url{https://huggingface.co/datasets/luzimu/WebGen-Bench}} evaluates the generation of interactive and functional websites from scratch. Its test split contains 101 website-generation instructions and 647 associated UI test cases, spanning categories such as content presentation, user interaction, and data management. We use this supplementary evaluation to check whether \method preserves the base model's webpage functionality, aesthetic alignment, and rendering reliability after RL training.

% Allow the main table to share a page with the setup and results discussion.
\begin{table}[t]
    \centering
    \caption{Comparison with open-source models on MM-WebGen-Bench. Multimodal Web Agents invoke tools and use the same evaluation protocol as \method. Avg. is the equally weighted mean of the six metrics, computed before rounding. All scores are shown to two decimal places. Higher is better; bold marks the best score in each column.}
    \label{tab:mm_webgen_results}
    \footnotesize
    \setlength{\tabcolsep}{4pt}
    \renewcommand{\arraystretch}{1.13}
    \newcommand{\relgain}[1]{%
        \textsubscript{\textcolor{ForestGreen}{\tiny +#1\%}}%
    }

    \begin{tabularx}{\linewidth}{
        l*{7}{>{\centering\arraybackslash}X}
    }
        \toprule
        \multirow{2}{*}{\textbf{Model}}
        & \multicolumn{3}{c}{\textbf{Global}}
        & \multicolumn{3}{c}{\textbf{Local}}
        & \multirow{2}{*}{\textbf{Avg.}} \\
        \cmidrule(lr){2-4}\cmidrule(lr){5-7}
        & Layout & Style & Aesthetics & Image & Video & Chart & \\

        \specialrule{\lightrulewidth}{\aboverulesep}{0pt}
        \rowcolor{black!5}
        \multicolumn{8}{l}{
            \rule{0pt}{2.3ex}\textit{Code-only one-shot}
        } \\
        Qwen2.5-Coder-7B-Instruct
        & 0.01 & 0.00 & 0.78 & 0.41 & 0.00 & 0.24 & 0.24 \\
        Qwen2.5-Coder-32B-Instruct
        & 0.09 & 0.03 & 0.84 & 0.39 & 0.02 & 0.28 & 0.27 \\
        Qwen3-Coder-30B-A3B-Instruct
        & 0.13 & 0.15 & 0.57 & 0.08 & 0.00 & 0.25 & 0.20 \\
        Qwen2.5-72B-Instruct
        & 0.10 & 0.02 & 0.82 & 0.40 & 0.00 & 0.25 & 0.27 \\

        \specialrule{\lightrulewidth}{\aboverulesep}{0pt}
        \rowcolor{black!5}
        \multicolumn{8}{l}{
            \rule{0pt}{2.3ex}\textit{Code-only agents with Bolt.diy}
        } \\
        Qwen2.5-Coder-7B-Instruct
        & 0.02 & 0.03 & 0.77 & 0.36 & 0.00 & 0.23 & 0.23 \\
        Qwen2.5-Coder-32B-Instruct
        & 0.08 & 0.02 & 0.85 & 0.48 & 0.02 & 0.31 & 0.29 \\
        Qwen3-Coder-30B-A3B-Instruct
        & 0.12 & 0.07 & 0.71 & 0.15 & 0.00 & 0.32 & 0.23 \\
        Qwen2.5-72B-Instruct
        & 0.07 & 0.03 & 0.83 & 0.31 & 0.05 & 0.30 & 0.26 \\

        \specialrule{\lightrulewidth}{\aboverulesep}{0pt}
        \rowcolor{black!5}
        \multicolumn{8}{l}{
            \rule{0pt}{2.3ex}\textit{Multimodal Web Agents}
        } \\
        Qwen2.5-Coder-7B-Instruct
        & 0.00 & 0.00 & 0.75 & 0.30 & 0.31 & 0.21 & 0.26 \\
        Qwen2.5-72B-Instruct
        & 0.15 & 0.08 & 0.86 & 0.48 & 0.54 & 0.36 & 0.41 \\
        Qwen3-8B
        & 0.03 & 0.02 & 0.81 & 0.25 & 0.34 & 0.25 & 0.28 \\
        Qwen3-32B
        & 0.13 & 0.04 & 0.89 & 0.52 & 0.65 & 0.40 & 0.44 \\
        Qwen3-30B-A3B-Thinking-2507
        & 0.13 & 0.08 & 0.90 & 0.46
        & \textbf{0.73} & \textbf{0.41} & 0.45 \\
        Qwen3-Coder-30B-A3B-Instruct
        & 0.24 & 0.10 & 0.89 & 0.45 & 0.44 & 0.35 & 0.41 \\
        Qwen3.5-9B
        & 0.24 & 0.08 & 0.92 & 0.57 & 0.52 & 0.34 & 0.45 \\

        \specialrule{\lightrulewidth}{\aboverulesep}{0pt}
        \rowcolor{blue!6}
        \method \rule{0pt}{2.3ex}
        & \textbf{0.32}\relgain{32.59}
        & \textbf{0.16}\relgain{100.00}
        & \textbf{0.93}\relgain{0.65}
        & \textbf{0.59}\relgain{3.11}
        & 0.55\relgain{4.51}
        & 0.39\relgain{13.55}
        & \textbf{0.49}\relgain{9.35} \\
        \specialrule{\heavyrulewidth}{0pt}{\belowrulesep}
    \end{tabularx}
\end{table}

\paragraph{Training Data.}
Our training data consist of web-generation scenarios synthesized by GPT-5.6-Terra. Each example contains only a scenario description, which serves as the agent's input instruction; no reference answers, solution plans, or reference webpage implementations are included. During RL training, the policy generates its own trajectories and webpage implementations conditioned on these scenarios and receives verifiable rewards from the rendered outputs. Thus, the scenarios define the tasks, while the rendering environment provides feedback for policy optimization.

\paragraph{Policy and Training Configuration.}
The Planner and Writer share a policy initialized from Qwen3.5-9B~\citep{qwen3.5}. We train LoRA adapters with rank 64 and scaling parameter 128 using AdamW at a learning rate of $10^{-6}$. Each instruction yields $G=4$ complete trajectories, sampled with temperature $0.9$ and top-$p=0.95$. The KL coefficient is $\beta=0.01$. The full method and both reward ablations are evaluated after 1,100 optimizer steps. To compute rewards, we render the generated HTML with media placeholders in Chromium using a $1440\times900$ viewport and score the full page. External resource requests are blocked and animations are frozen to reduce rendering variability.

\paragraph{Multimodal Asset Generation.}
For multimodal evaluation, we complete the webpages using image assets from Wan2.1-T2V-14B and video assets from Wan2.2-T2V-A14B, conditioned on the agent's asset descriptions. Wan2.2-T2V-A14B~\citep{wan2025wan} uses noise-specialized experts for text-to-video generation. These external asset generators remain fixed during GRPO training. Asset synthesis is separate from the online training loop, which computes rewards from rendered pages containing placeholders without invoking either Wan model or an external reward judge.
% Official model descriptions (bibliography entries intentionally not added):
% https://github.com/Wan-Video/Wan2.1#run-text-to-image-generation
% https://huggingface.co/Wan-AI/Wan2.2-T2V-A14B

\paragraph{Evaluation Metrics.}
On MM-WebGen-Bench, we report the normalized layout, style, aesthetics, image, video, and chart scores, together with their arithmetic mean~\citep{li2026mm}. On WebGen-Bench, we report Functional Success Rate (FSR), Aesthetic Alignment Score (AAS), and Valid Render Ratio (VRR)~\citep{jiang2026webgen}. FSR and VRR are expressed as percentages. Higher values indicate better performance for all reported metrics. These benchmark metrics are used for final evaluation, not as training rewards. Green subscripts in Table~\ref{tab:mm_webgen_results} show relative improvements over Qwen3.5-9B, calculated from the unrounded scores.

\subsection{Quantitative Results}
\label{sec:quantitative_results}

% Start wrapping while enough space remains, keeping both comparisons together.
\begingroup
\raggedright
\begin{wraptable}{R}{0.5\textwidth}
    \centering
    \captionsetup{font={footnotesize,it}}
    \caption{Supplementary evaluation of base-model capability preservation on WebGen-Bench. FSR and VRR are percentages. Higher is better for all metrics, and bold marks the best displayed value in each column.}
    \label{tab:webgen_results}
    \footnotesize
    \setlength{\tabcolsep}{3pt}
    \renewcommand{\arraystretch}{1.08}
    \begin{tabularx}{\linewidth}{Xrrr}
        \toprule
        \textbf{Model} & \textbf{FSR (\%)} & \textbf{AAS} & \textbf{VRR (\%)} \\

        \specialrule{\lightrulewidth}{\aboverulesep}{0pt}
        \rowcolor{black!5}
        \multicolumn{4}{l}{
            \rule{0pt}{2.3ex}\textit{Proprietary models}
        } \\
        GPT-5 & 46.53 & 3.34 & 90.43 \\
        GPT-4.1 & 43.91 & 3.78 & 82.09 \\
        o3 & 42.86 & 3.55 & 81.08 \\
        o4-mini & 27.29 & 3.31 & 56.52 \\
        GPT-4o & 21.60 & 3.31 & 85.71 \\
        Claude-Sonnet-4 & 46.13 & 3.86 & 86.05 \\
        Claude-3.7-Sonnet & \textbf{57.72} & 3.90 & 84.00 \\
        Gemini-2.5-Pro & 36.31 & 3.89 & 83.33 \\

        \specialrule{\lightrulewidth}{\aboverulesep}{0pt}
        \rowcolor{black!5}
        \multicolumn{4}{l}{
            \rule{0pt}{2.3ex}\textit{Open-source models}
        } \\
        DeepSeek-R1 & 30.25 & 3.67 & 42.86 \\
        Qwen2.5-Coder-7B-Instruct & 1.59 & 2.73 & 30.56 \\
        Qwen2.5-72B-Instruct & 2.54 & 3.14 & 8.86 \\
        Qwen3-8B & 3.72 & 2.57 & 12.50 \\
        Qwen3-32B & 18.69 & 3.39 & 59.42 \\
        Qwen3-30B-A3B-Thinking-2507 & 9.30 & 2.60 & 23.81 \\
        Qwen3-Coder-30B-A3B-Instruct & 6.06 & 2.90 & 32.81 \\
        WebGen-R1-7B & 29.21 & 3.94 & 95.89 \\

        \specialrule{\lightrulewidth}{\aboverulesep}{0pt}
        \rowcolor{black!5}
        \multicolumn{4}{l}{
            \rule{0pt}{2.3ex}\textit{Our evaluations}
        } \\
        Qwen3.5-9B & 25.04 & 3.84 & 99.01 \\

        \specialrule{\lightrulewidth}{\aboverulesep}{0pt}
        \rowcolor{blue!6}
        \method \rule{0pt}{2.3ex}
        & 25.50 & \textbf{4.09} & \textbf{100.00} \\
        \specialrule{\heavyrulewidth}{0pt}{\belowrulesep}
    \end{tabularx}
\end{wraptable}

\paragraph{Main Results on MM-WebGen-Bench.}
Table~\ref{tab:mm_webgen_results} compares \method with open-source models in code-only and multimodal agent settings. The code-only results are taken from \citet{li2026mm}. All models in the Multimodal Web Agents group invoke tools and follow the same evaluation protocol as \method. \method achieves the highest average score of 0.49 and leads in layout, style, aesthetics, and image quality. It improves all six metrics over Qwen3.5-9B, with the largest gains in layout and style. Although Qwen3-30B-A3B-Thinking-2507 obtains higher video and chart scores, \method achieves a higher average across the six dimensions.

\paragraph{Capability Preservation on WebGen-Bench.}
Table~\ref{tab:webgen_results} examines whether the multimodal improvements come at the expense of the base model's general webpage-generation capabilities. Results reported by \citet{jiang2026webgen} provide additional context, while the key comparison is between \method and its base model, Qwen3.5-9B. FSR remains comparable, increasing from 25.04\% to 25.50\%, while AAS rises from 3.84 to 4.09 and VRR from 99.01\% to 100.00\%. No degradation is observed across these three metrics, indicating that the improvements on our primary multimodal benchmark are achieved without compromising the evaluated base-model capabilities.

\subsection{Ablation Study}
\label{sec:ablation_study}

Table~\ref{tab:mm_webgen_ablation} compares three training runs: DOM geometry alone, screenshot feedback alone, and both rewards together. None uses a VLM judge during training; the scores come from evaluating completed webpages on MM-WebGen-Bench. With geometry alone, layout (0.24) and style (0.08) match Qwen3.5-9B without RL to two decimal places. Even when the weighted centroid of the elements lies at the page center, the largest connected region of similar color can lie mostly on one side. Adding the screenshot reward, which measures this left--right imbalance, raises layout to 0.32 and style to 0.16.

With screenshot feedback alone, style improves over the base model, but layout does not. Even if the dominant region is evenly distributed, text can still overflow its card or two controls can overlap. The DOM term checks both defects directly. With both rewards, \method averages 0.49 across the six metrics, compared with 0.45 for geometry alone and 0.46 for screenshot feedback alone. Image, video, and chart scores are also highest with both rewards. The clearest gains are in layout and style; the aesthetics scores of all three trained models round to 0.93.

% Finish wrapping before the full-width ablation table and later subsections.
\par
\ifnum\value{WF@wrappedlines}>1
    \vspace{\dimexpr\value{WF@wrappedlines}\baselineskip\relax}
\fi
\WFclear
\endgroup
\begin{table}[t]
    \centering
    \caption{Reward ablations on MM-WebGen-Bench, including Qwen3.5-9B without RL. The screenshot and geometry terms denote the visual imbalance penalty and DOM-based layout reward, respectively. Avg. is the mean of the six metrics, computed before rounding. Higher is better; bold marks the best displayed value in each column, including ties.}
    \label{tab:mm_webgen_ablation}
    \footnotesize
    \setlength{\tabcolsep}{3.5pt}
    \renewcommand{\arraystretch}{1.15}
    \begin{tabularx}{\linewidth}{l*{7}{>{\centering\arraybackslash}X}}
        \toprule
        \textbf{Model / variant}
        & Layout & Style & Aesthetics & Image & Video & Chart
        & \textbf{Avg.} \\
        \midrule
        Qwen3.5-9B
        & 0.24 & 0.08 & 0.92 & 0.57 & 0.52 & 0.34 & 0.45 \\
        \method w/o screenshot term
        & 0.24 & 0.08 & 0.93 & 0.56 & 0.53 & 0.38 & 0.45 \\
        \method w/o geometry term
        & 0.23 & 0.13 & 0.93 & 0.58 & 0.54 & 0.38 & 0.46 \\

        \specialrule{\lightrulewidth}{\aboverulesep}{0pt}
        \rowcolor{blue!6}
        \method \rule{0pt}{2.3ex}
        & \textbf{0.32}
        & \textbf{0.16}
        & \textbf{0.93}
        & \textbf{0.59}
        & \textbf{0.55}
        & \textbf{0.39}
        & \textbf{0.49} \\
        \specialrule{\heavyrulewidth}{0pt}{\belowrulesep}
    \end{tabularx}
\end{table}

\subsection{Training Dynamics}
\label{sec:training_dynamics}

\begin{figure}[t]
    \centering
    \captionsetup[subfigure]{font=footnotesize,skip=2pt}
    \begin{subfigure}[t]{0.48\linewidth}
        \centering
        \includegraphics[width=\linewidth]{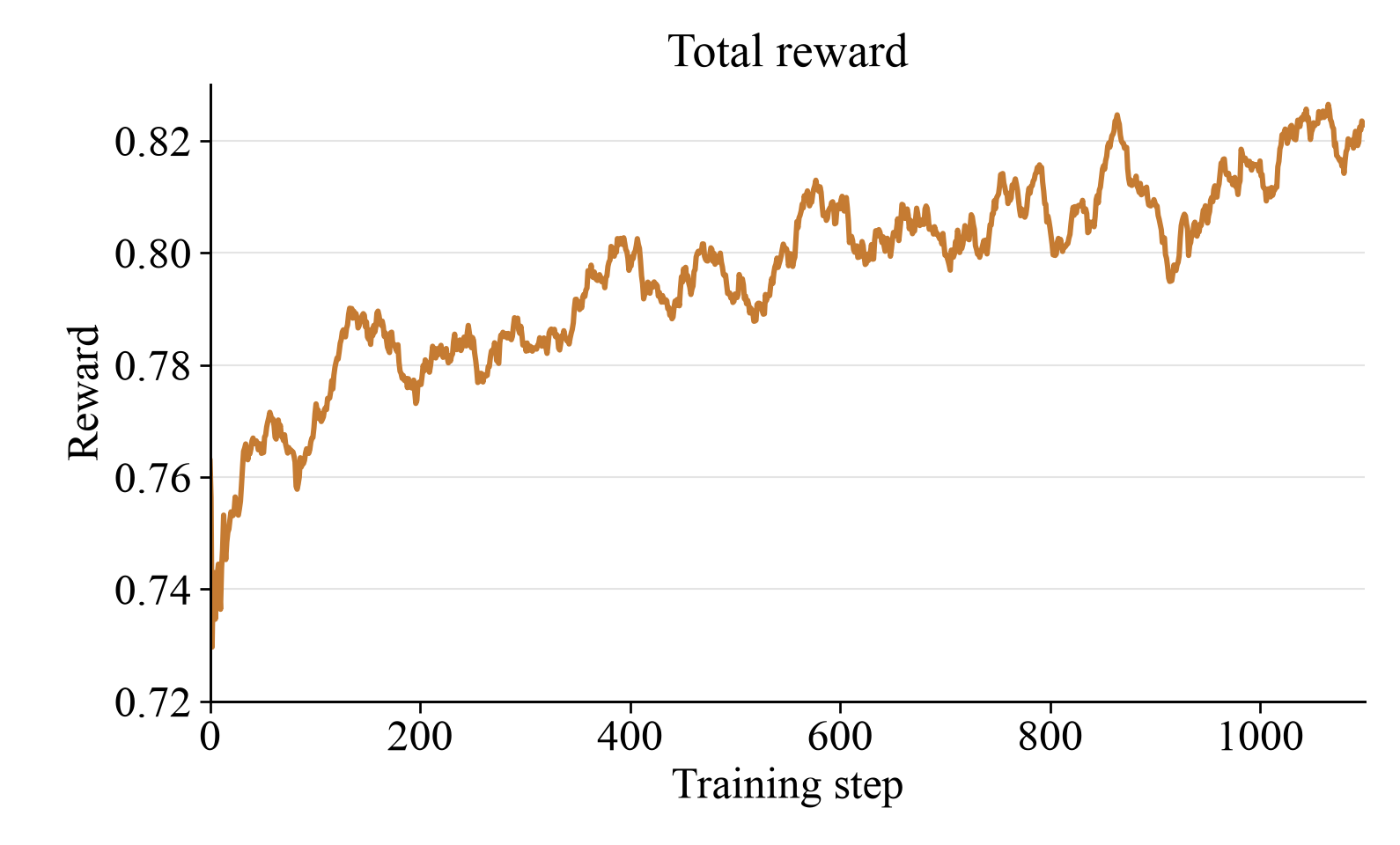}
        \caption{}
        \label{fig:training_total_reward}
    \end{subfigure}\hfill
    \begin{subfigure}[t]{0.48\linewidth}
        \centering
        \includegraphics[width=\linewidth]{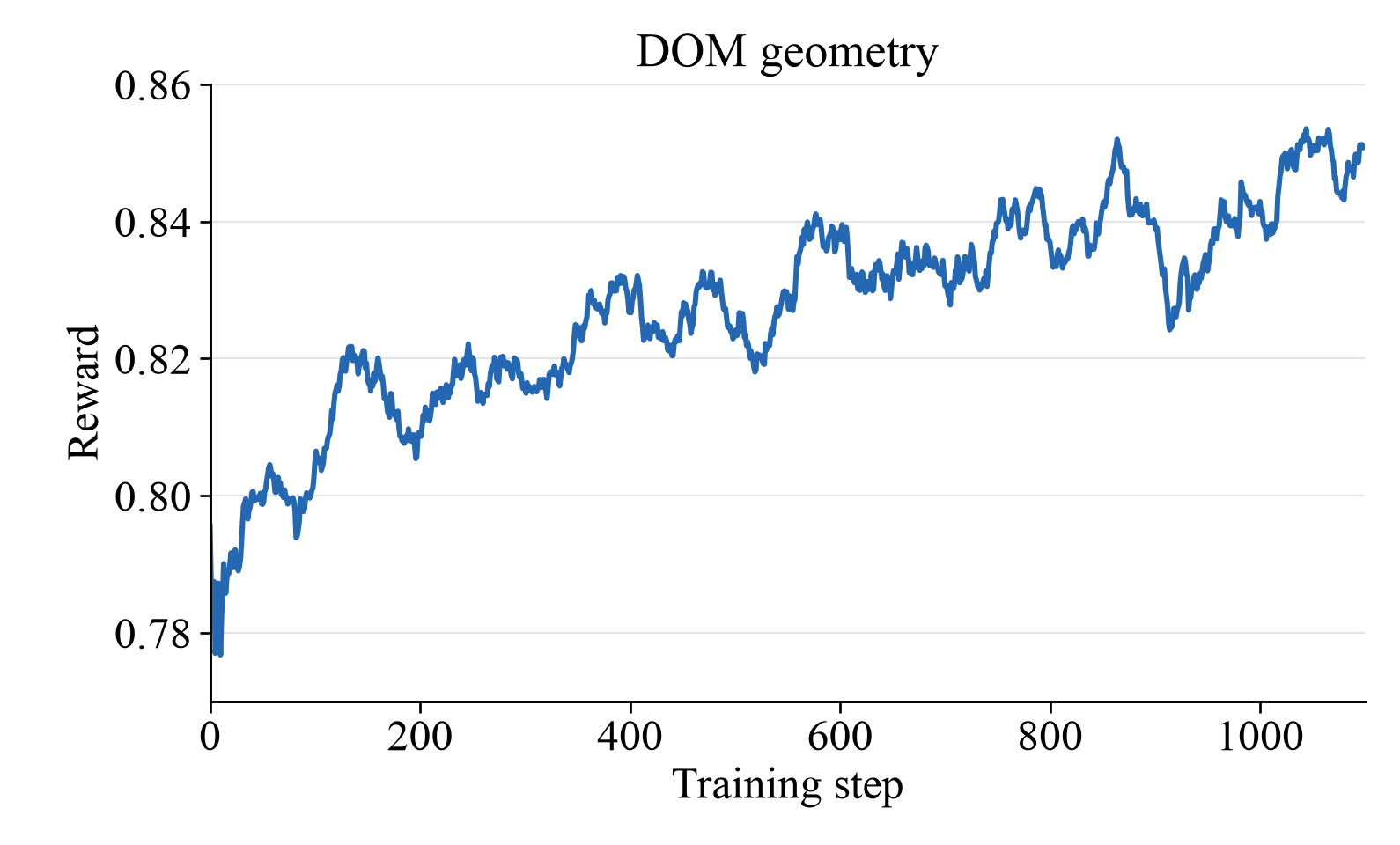}
        \caption{}
        \label{fig:training_dom_geometry}
    \end{subfigure}

    \medskip
    \begin{subfigure}[t]{0.48\linewidth}
        \centering
        \includegraphics[width=\linewidth]{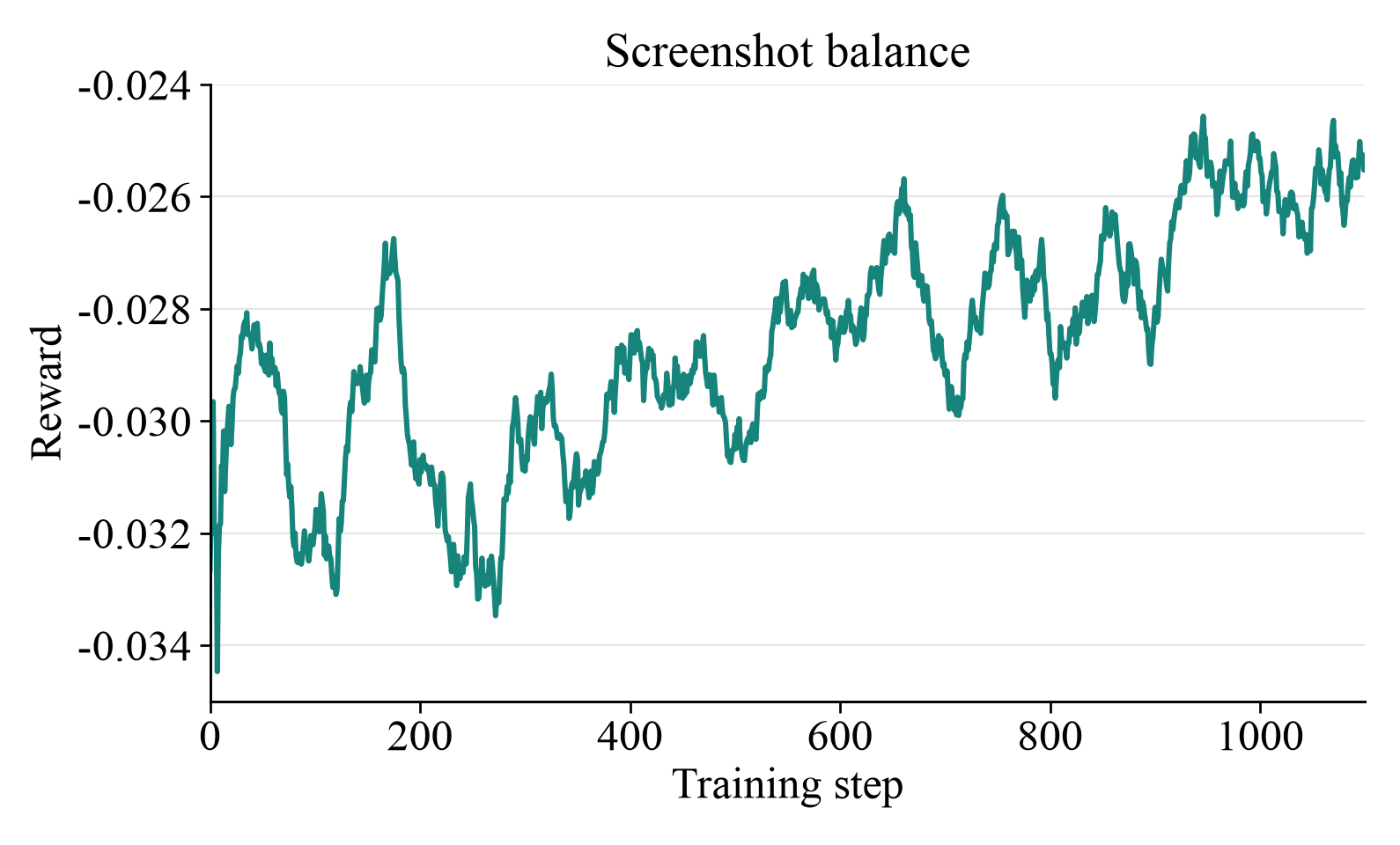}
        \caption{}
        \label{fig:training_screenshot_balance}
    \end{subfigure}\hfill
    \begin{subfigure}[t]{0.48\linewidth}
        \centering
        \includegraphics[width=\linewidth]{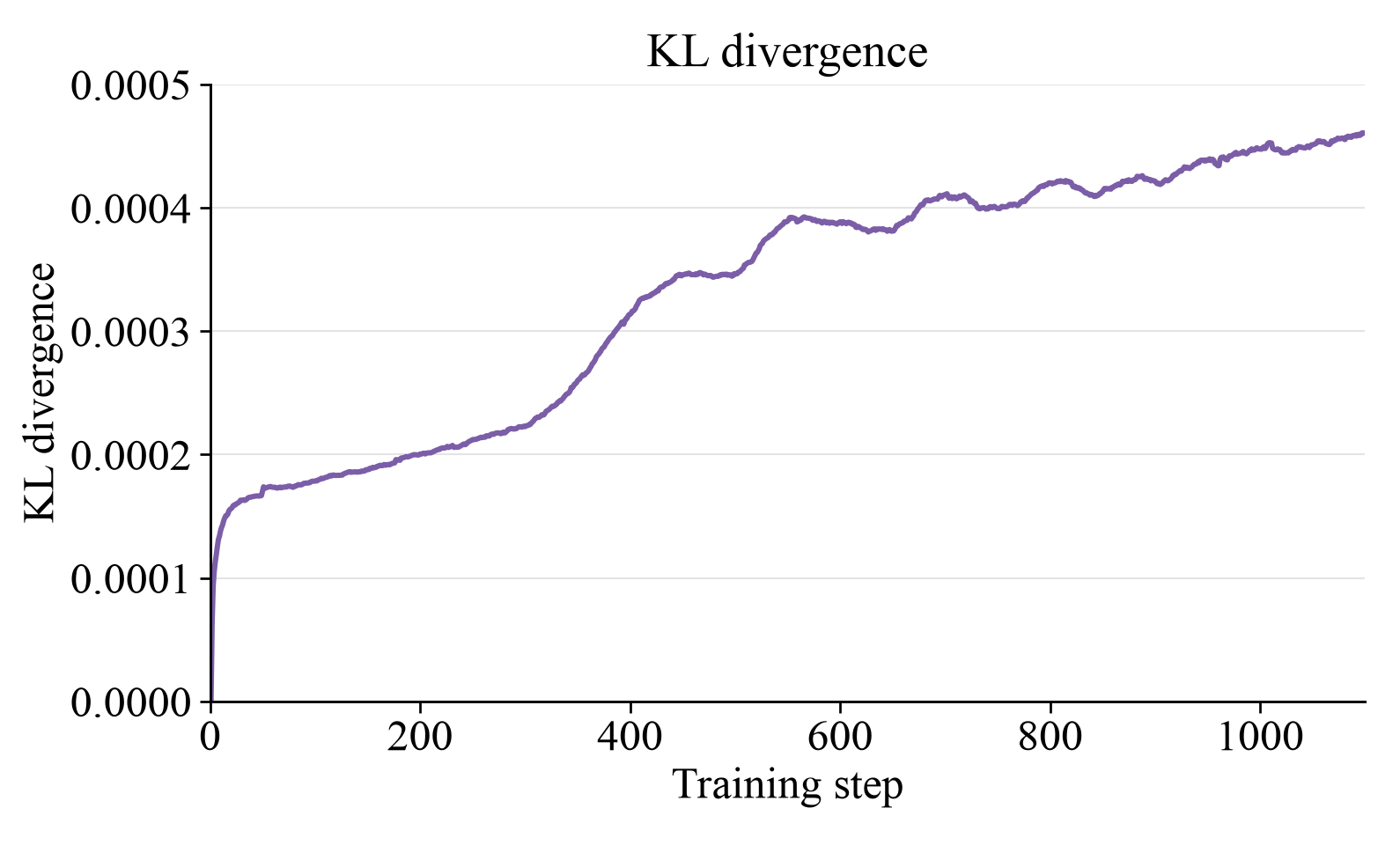}
        \caption{}
        \label{fig:training_kl_divergence}
    \end{subfigure}
    \caption{Training dynamics of \method with a 50-step moving average: total reward, its DOM geometry and screenshot balance components, and KL divergence from the reference policy. A less negative screenshot balance reward indicates a smaller imbalance penalty.}
    \label{fig:training_dynamics}
\end{figure}

As shown in Figure~\ref{fig:training_dynamics}, the total reward and DOM geometry reward increase overall during training despite local fluctuations. The screenshot balance reward also becomes less negative, indicating a decrease in the measured visual imbalance. Meanwhile, KL divergence from the reference policy grows gradually but remains small over the displayed training interval. These trends indicate progress on the training objective while the policy remains close to the reference policy. Final webpage quality is assessed separately using the evaluation protocol described above.

\subsection{Case Study}
\label{sec:case_study}

\begin{figure}[t]
    \centering
    \includegraphics[width=\linewidth]{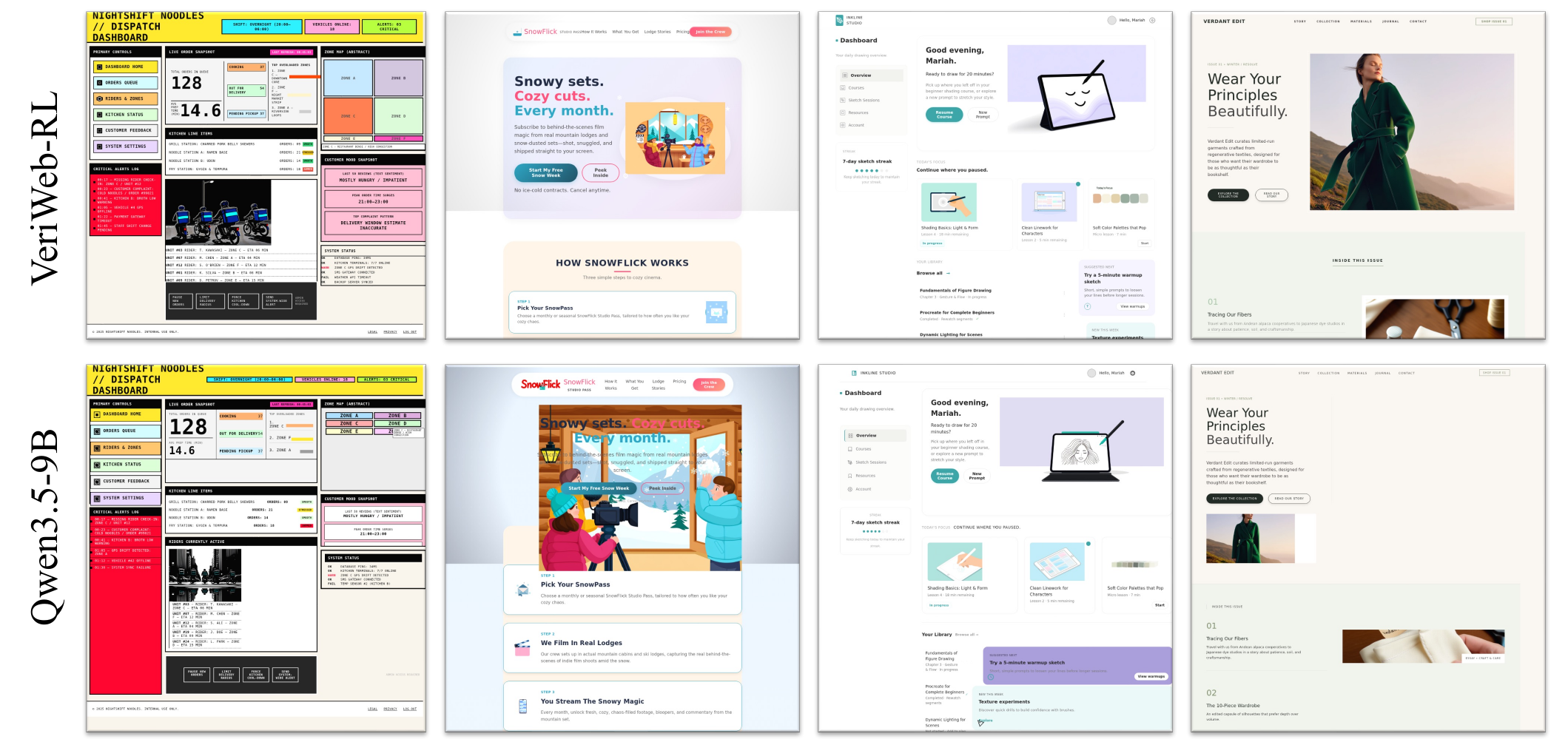}
    \caption{Qualitative comparison of four webpage examples generated by \method (top) and Qwen3.5-9B (bottom). Each column presents corresponding outputs for the same scenario.}
    \label{fig:case_study}
\end{figure}

The two dashboards in Figure~\ref{fig:case_study} show how panel size affects the presentation of the same information.
On the Nightshift Noodles dispatch dashboard (first column), both models show the order queue, alerts, and a color-coded zone map. Qwen3.5-9B compresses the zones into narrow strips at the top of a largely empty panel. \method gives zones A through D most of the map area, making them easier to distinguish, and places a larger photograph of the riders above the dispatch list.
On the Inkline Studio drawing dashboard (third column), both pages have a left navigation bar and three lesson cards. Below the cards, the base model places a wide warmup panel beside a narrow course list: the title ``Fundamentals of Figure Drawing'' wraps across several lines. In \method, the same title fits on one line beside a narrower warmup panel.

Image size changes in opposite directions on the two landing pages.
On the SnowFlick subscription page (second column), Qwen3.5-9B overlays the headline, description, and two buttons on the winter illustration. \method places a smaller illustration to the right of the text, so the colored headline sits on a plain background, and the ``How SnowFlick Works'' heading is visible below.
On the Verdant Edit fashion page (fourth column), by contrast, Qwen3.5-9B places a small photograph of the green coat below the buttons, leaving the right side of the opening section largely empty. \method places a much larger photograph beside the same ``Wear Your Principles Beautifully'' headline, making the garment more prominent without covering the text.

\section{Conclusion}
\label{sec:conclusion}

We presented \method, an agentic reinforcement learning framework that improves multimodal webpage generation using verifiable feedback from rendered pages. By combining browser-grounded geometry with screenshot-level visual structure, \method jointly optimizes planning and HTML generation through GRPO without a VLM reward judge or reference webpage implementations. Our primary evaluation on MM-WebGen-Bench shows improvements over Qwen3.5-9B across all six dimensions, while reward ablations support the complementary contributions of geometry and screenshot feedback. Supplementary results on WebGen-Bench show no observed degradation in functionality, aesthetic alignment, or rendering reliability relative to the base model. Together, these results support the use of rendered-page structure as a source of supervision for web-generation agents.

% Keep the remaining experiment figures out of the references without a forced page.
\FloatBarrier
\bibliography{iclr2027_conference}
\bibliographystyle{colm2025_conference}

\appendix
\section{DOM-Based Layout Reward Details}
\label{app:dom_reward}

This appendix details the scoring rules for the browser-grounded reward in Section~\ref{sec:dom_reward}. All coordinates refer to the complete rendered page, not just the initial viewport. After flattening and deduplicating the extracted elements, the scorer retains their bounding boxes, semantic categories, and parent--child relationships. Text glyph boxes support overlap checks, while media placeholders preserve the geometry of the planned visual assets.

\subsection{Penalty-to-Reward Mappings}

We use the clipping function $\Pi(u)=\min\{1,\max\{0,u\}\}$ and the decreasing smooth mapping
\begin{equation}
S(u)=1-3u^2+2u^3,\qquad 0\leq u\leq1.
\label{eq:dom_smooth_mapping}
\end{equation}
Thus, a normalized penalty of zero maps to a reward of one, and a penalty of one maps to a reward of zero. Collision and balance use this smooth mapping, whereas boundary clearance uses a clipped linear penalty. These mappings produce scalar feedback for each trajectory without requiring differentiation through the browser.

\subsection{Collision: Overlap, Escape, and Overflow}

Let $P_{\mathrm{pair}}$, $P_{\mathrm{escape}}$, and $P_{\mathrm{overflow}}$ denote the penalties for unintended element overlap, escape from parent containers, and page overflow, respectively. The aggregate penalty and corresponding reward are
\begin{equation}
\begin{aligned}
P_{\mathrm{col}} &= 0.60P_{\mathrm{pair}}+0.20P_{\mathrm{escape}}+0.20P_{\mathrm{overflow}},\\
R_{\mathrm{col}} &= S\!\left(\Pi\!\left(\frac{P_{\mathrm{col}}}{0.20}\right)\right).
\end{aligned}
\label{eq:dom_collision_details}
\end{equation}

Overlap checks use semantic categories, DOM hierarchy, and text glyph geometry to distinguish disruptive intersections from permitted containment and layering. Placeholder labels and descriptions are ignored in these checks. Pairwise overlap scoring is normalized by the summed area of the scored elements and uses an overlap scale factor of $15$. The escape penalty includes all eligible child elements in its denominator, including those that remain within their containers. When the scorer detects a designated severe layout-collapse condition, it directly sets the collision component to zero; this override applies to $R_{\mathrm{col}}$, not automatically to the complete webpage reward.

\subsection{Boundary: Category-Aware Edge Clearance}

For page width $W$ and full rendered height $H$, the horizontal and vertical safety margins are $0.015W$ and $0.020H$, respectively. The scorer measures clearance shortfalls for elements that require margins, such as text, controls, and cards, while exempting recognized full-bleed regions. Let $P_{\mathrm{bd}}$ denote the category-weighted aggregation of the per-element horizontal and vertical shortfalls, which are averaged across the two directions. The boundary reward is
\begin{equation}
R_{\mathrm{bd}}=1-\Pi\!\left(\frac{P_{\mathrm{bd}}}{0.75}\right).
\label{eq:dom_boundary_details}
\end{equation}
Consequently, adequate clearance incurs no boundary penalty, while increasingly severe margin violations progressively reduce the reward. Vertical clearance is assessed against the full page height, so the bottom of the initial viewport is not treated as the page boundary.

\subsection{Balance: Geometric Centroid and Media Awareness}

The centroid $\mathbf{C}=(C_x,C_y)$ is weighted by element area and semantic category, as defined in the main text. Its displacement from the normalized page center is measured by
\begin{equation}
d(\mathbf{C})=\sqrt{\left(\frac{C_x-0.5}{0.10}\right)^2+\left(\frac{C_y-0.5}{0.18}\right)^2}.
\label{eq:dom_centroid_distance}
\end{equation}
The horizontal scale is smaller than the vertical scale, so equal-sized normalized displacements are penalized more strongly in the horizontal direction. For either element-weighting scheme, the branch score is
\begin{equation}
B(\mathbf{C})=S\!\left(\Pi\!\left(\frac{d(\mathbf{C})-0.5}{2.0-0.5}\right)\right).
\label{eq:dom_balance_mapping}
\end{equation}
Distances up to $0.5$ receive the maximum branch score, and distances of $2.0$ or greater receive zero. This tolerance avoids requiring every layout to have an exactly centered centroid.

We compute $\mathbf{C}_{\mathrm{orig}}$ under the original element-weighting scheme and $\mathbf{C}_{\mathrm{media}}$ under a media-aware scheme. The latter treats image and video placeholders as visual assets with category weight $1.2$, and chart placeholders with category weight $1.3$, while ignoring their labels and descriptive text. The final geometric balance reward combines the two branch scores:
\begin{equation}
R_{\mathrm{bal}}=0.80B(\mathbf{C}_{\mathrm{orig}})+0.20B(\mathbf{C}_{\mathrm{media}}).
\label{eq:dom_balance_mixture}
\end{equation}
This DOM-based centroid reward is distinct from the screenshot-level penalty, which measures the left--right distribution of the largest connected visual region.

\subsection{Available Components and Reward Scope}

Let $\mathcal{A}\subseteq\{\mathrm{col},\mathrm{bd},\mathrm{bal}\}$ contain the components for which a score is available, with nominal weights $w_{\mathrm{col}}=0.50$, $w_{\mathrm{bd}}=0.25$, and $w_{\mathrm{bal}}=0.25$. The general combination is
\begin{equation}
R_{\mathrm{browser}}=
\begin{cases}
\displaystyle\frac{\sum_{k\in\mathcal{A}}w_kR_k}{\sum_{k\in\mathcal{A}}w_k}, & \mathcal{A}\ne\varnothing,\\[6pt]
0, & \mathcal{A}=\varnothing.
\end{cases}
\label{eq:dom_available_components}
\end{equation}
A component with a valid score of zero remains in the average; only unavailable components are excluded. A successfully processed page with no scorable elements can therefore receive a geometric score of zero. This differs from the failure reward assigned to invalid plans or failures in rendering or scoring.

No additional spacing, alignment, or coverage terms contribute to this combination, and no complexity-based correction is applied to the geometric score used for training. For a successfully evaluated page, this score is combined with the screenshot penalty as $R_{\mathrm{veri}}=R_{\mathrm{browser}}-0.5P_{\mathrm{visual}}$, without further clipping the final reward to $[0,1]$. The DOM reward measures geometric organization, not semantic completeness or the quality of media content; these properties are assessed separately in the final benchmark evaluation.

\end{document}